%% file: main.tex
\documentclass[11pt]{article}

\usepackage[preprint]{acl}
\usepackage{times}
\usepackage{latexsym}
\usepackage[T1]{fontenc}
\usepackage[utf8]{inputenc}
\usepackage{microtype}
\usepackage{inconsolata}
\usepackage{amsmath}
\usepackage{amssymb}
\usepackage{amsthm}
\usepackage{booktabs}
\usepackage{graphicx}
\usepackage{xcolor}
\usepackage{enumitem}
\usepackage{xspace}
\usepackage{tikz}
\usetikzlibrary{arrows.meta,calc,positioning,fit}
\usepackage{algorithm}
\usepackage{algpseudocode}

\newtheorem{proposition}{Proposition}

\newcommand{\method}{\textup{\textsc{Cognate}}\xspace}
\newcommand{\hv}[1]{{?}#1}
\newcommand{\chk}{\mathsf{Chk}}
\newcommand{\lib}{\mathcal{L}}
\newcommand{\eg}{\mathcal{E}}

\title{Recognizing Recurring LLM Reasoning Mistakes up to Equivalence and Repairing Them with Certificates}

\author{
    Yuhang Chen$^{1}$, Zeyu Lin$^{2}$,
    Mingrui Wang$^{3}$, Haotian Xu$^{1}$ \\[3pt]
    $^{1}$Zhejiang University of Technology \\
    $^{2}$Ningbo University,
    $^{3}$Hangzhou Dianzi University \\[4pt]
    \texttt{\{yuhangchen,haotianxu\}@zjut.edu.cn} \\
    \texttt{zeyulin@nbu.edu.cn},
    \texttt{mingruiwang@hdu.edu.cn}
}

\begin{document}
\maketitle

\begin{abstract}
Conflict-driven search for language-model reasoning can lift a certified
conflict into a schema, claim patterns with variables and a side condition, that
prunes the same mistake in later problems.  Such schemas fire only on syntactic
instances of their patterns, say what not to do but not what to do instead, and
are learned anew in every task family.  We present \method.  Proposals enter an
e-graph saturated with rewrite rules that the family's axioms prove, so a schema
fires on any provably equal claim and every match remains a proof of
inconsistency.  A computer algebra system turns each conflict's certificate
into a repair template that replaces a matched claim by the value the axioms
entail, certified interpretations carry schemas and repairs between families
such as speed, flow, and work problems, and the algebraic steps of open-ended
problems form a certified fragment.  All four mechanisms provably preserve soundness.  On six certified streams with Qwen2.5-7B, \method reaches 83.8\%
average accuracy, 2.4 points above learned entailment matching with 19.8\% fewer
tokens, and loses no reachable solution, whereas learned entailment loses 1.3
points.  E-matching recognizes 82.4\% of recurring mistakes against 51.3\% for
syntax, and on MATH-500 fragment schemas raise accuracy from 72.0\% to 74.4\%.
\end{abstract}

\section{Introduction}
\label{sec:intro}

\begin{figure*}[t]
\centering
\resizebox{\textwidth}{!}{\input{figures/overview.tex}}
\caption{\method on the example of Appendix~\ref{app:example}.  (a)~In a
speed problem, averaging two speeds over equal distances fails a check, and the
conflict lifts to a schema with a side condition and a repair template.  A
certified interpretation $\iota$ from speed to flow problems, whose translated
axioms are theorems of the flow family, carries the schema and its repair to
flow problems before any of them has failed.  (b)~In a new flow problem, the
proposal $\bar q=3\cdot\frac12+6\cdot\frac12$ is not a syntactic instance of the
pattern $(\hv{q_1}+\hv{q_2})/2$, but in the e-graph saturated with the family's
rewrite rules it shares an e-class with $(3+6)/2$; the given volumes put
$V_1$, $V_2$, and $12$ in one class.  (c)~The side condition holds, so \method
replaces the proposal by the certified repair, the harmonic mean
$4$\,L/min, instead of pruning it and resampling.}
\label{fig:overview}
\end{figure*}
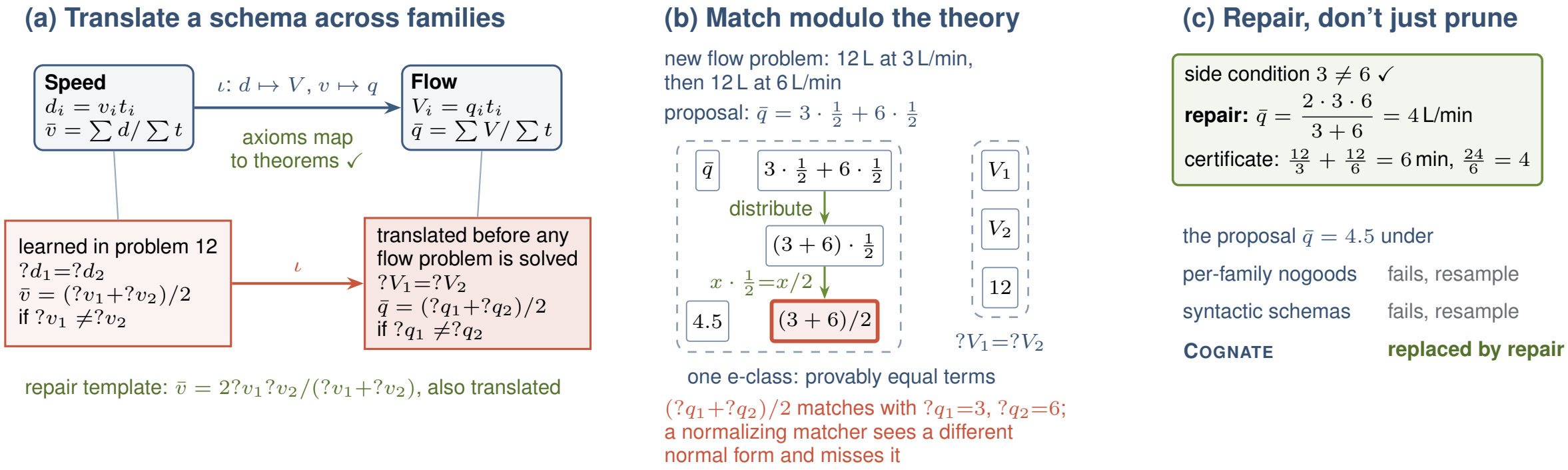

Language models make the same reasoning mistakes in many problems.  A model
that averages two speeds over equal distances does so in every round trip it
meets, and one that expands $(a+b)^2$ as $a^2+b^2$ does so wherever the
expression appears.  Conflict-driven search catches such a mistake when a check
fails, records the claims that caused the failure as a nogood, and prunes later
proposals that recreate it \citep{silva1999grasp,kambhampati2024llmmodulo}.
Explanation-based generalization goes further: it replaces the constants of a
certified conflict by variables as long as a symbolic checker still proves the
failure, which yields a \emph{schema} that applies to every problem of the task
family \citep{mitchell1986ebg,dejong1986ebl}.

Three limits remain.  First, a schema fires only on proposals whose normalized
form is a syntactic instance of its patterns.  Normalization can sort the
arguments of a sum, but the claim $\bar q=3\cdot\frac12+6\cdot\frac12$ is the
arithmetic mean of 3 and 6 only after distributing, and a model phrases the same
mistake in many such forms.  Learned entailment recognizes more of them but
also prunes valid reasoning.  Second, a schema says what not to do.  After
pruning, the model resamples, and it may repeat the mistake in another form
before finding the right claim, although the certificate of the conflict
already determines it.  Third, schemas are tied to the axioms of one family, so
the averaging mistake learned on speed problems is rediscovered on flow, work,
and price problems, which share the same structure under different symbols.

\method addresses each limit with a certified mechanism
(Figure~\ref{fig:overview}).  Its contributions are:
\begin{itemize}[leftmargin=*,itemsep=1pt,topsep=2pt]
\item \textbf{Matching modulo the theory} (Section~\ref{sec:ematch}).  The
claims of a state enter an e-graph \citep{nelson1980fast,willsey2021egg}
saturated with rewrite rules, each proved from the family's axioms, and schemas
are matched by e-matching \citep{demoura2007efficient}.  A schema then fires on
any claim that the rules prove equal to an instance of its patterns, and every
match still proves the state inconsistent (Proposition~\ref{prop:ematch}).
\item \textbf{Certified repair templates} (Section~\ref{sec:repair}).  From
each conflict, a computer algebra system solves the remaining patterns and the
axioms for the term that the faulty claim defines.  When the schema fires, the
proposal is replaced by the solved claim, which the axioms and the matched
claims entail (Proposition~\ref{prop:repair}).
\item \textbf{Transfer across task families} (Section~\ref{sec:interp}).
Interpretations between families map symbols to terms and are accepted only if
every translated axiom is a theorem of the target family.  Certified schemas and
repairs translate along them and stay certified
(Proposition~\ref{prop:interp}), so a family inherits the mistakes others have
already made.
\item \textbf{Certified fragments of open-ended tasks}
(Section~\ref{sec:fragment}).  On tasks such as competition mathematics, no
checker certifies the answer, but algebraic claims can be decided exactly.
\method certifies conflicts within this fragment and prunes recurring algebra
mistakes across problems without pruning any trace whose algebraic claims are
true.
\end{itemize}
On six certified task streams, \method reaches 83.8\% average accuracy with
Qwen2.5-7B, 2.4 points above learned entailment matching, with 19.8\% fewer
generated tokens and 21.0\% fewer checker calls, and without losing a reachable
solution.  A new family that starts from translated schemas is 4 to 5 points more
accurate in its first 100 problems, and on MATH-500 fragment schemas add 2.4
points (Section~\ref{sec:experiments}).

\section{Preliminaries}
\label{sec:prelim}

\paragraph{Families and claims.}
A task family has a signature $\Sigma$ of function and relation symbols and
axioms $T$ over $\Sigma$, such as the definitions of rates and averages or the
rules of a planning domain; the axioms contain no problem constants.  A
reasoning step emits a \emph{claim}, an atom over $\Sigma$ and the constants of
the problem, such as $\bar v=(60+40)/2$ or $\mathsf{clear}(b)$, and a state $s$
is the set of claims made so far, including the givens.

\paragraph{Certified conflicts and schemas.}
When a check fails, a conflict extractor returns claims $C\subseteq s$ and a
predicate $\phi$ over their constants.  The conflict is \emph{certified} if a
symbolic checker $\chk$ proves $T\cup C\cup\{\phi\}\vdash\bot$.  A \emph{schema}
$\sigma=(P,\psi)$ is a set of patterns $P$, atoms whose leaves may be variables
$\hv u$, and a side condition $\psi$ over those variables.  It is certified if
\begin{equation}
  T\vdash\forall\bar u\,\Bigl(\psi(\bar u)\rightarrow\neg\textstyle\bigwedge P(\bar u)\Bigr).
  \label{eq:certified}
\end{equation}
Lifting obtains a schema from a certified conflict by replacing constants with
variables, one occurrence at a time, and keeping each replacement that $\chk$
still certifies, with the condition it returns
\citep{mitchell1986ebg,dejong1986ebl}.  A certified schema never prunes a valid
solution of any problem in the family: if it matches a state, the state is
inconsistent with $T$.

\paragraph{Syntactic matching.}
A schema matches a state $s$ under a substitution $\theta$ if
$P\theta\subseteq s$ and $\psi\theta$ holds.  With claims normalized by fixed
rules, such as sorting commutative arguments and canonicalizing numbers, this
test is syntactic: it detects a recurrence only when the normal form of the
proposal is an instance of a pattern.

\section{\method}
\label{sec:method}

\method keeps the search loop of conflict-driven reasoning: the model proposes
a claim, the library is consulted before the verifier, and failed checks yield
certified conflicts that are lifted into schemas.  It changes how schemas are
matched, what happens when one fires, which families a schema reaches, and which
tasks can have certified schemas at all (Algorithm~\ref{alg:cognate}).

\subsection{Matching Modulo the Theory}
\label{sec:ematch}

\paragraph{Rewrite rules.}
Each family comes with a set $R$ of equations $\ell\approx r$, such as
commutativity and associativity of $+$ and $\cdot$, distributivity, unit
conversions, $x\cdot\frac12\approx x/2$, and definitional unfoldings such as
$\mathsf{mean}(a,b)\approx(a+b)/2$.  A rule is admitted only if $\chk$ proves
$T\vdash\forall\bar x\,(\ell=r)$, once, when the rule set is built, so rules can
be written by hand or proposed by a language model without risk.

\paragraph{The e-graph of a state.}
\method keeps an e-graph $\eg(s)$, a set of e-classes of terms closed under
congruence \citep{nelson1980fast}.  It contains every term of every claim in
$s$.  A claim $t_1=t_2$ merges the classes of $t_1$ and $t_2$, and any other atom
$A$ is merged with the constant $\top$.  \method then applies the rules of $R$ to
saturation \citep{tate2009equality,willsey2021egg}, within a bound on iterations
and nodes, and an e-class analysis folds exact rational constants, so a class
that contains a numeral knows its value.

\paragraph{E-matching.}
A schema matches $\eg(s)$ under $\theta$ if for every pattern $t_1=t_2$ in $P$ the
terms $t_1\theta$ and $t_2\theta$ are represented in one e-class, for every other
pattern $A$ the term $A\theta$ is in the class of $\top$, and $\psi\theta$ holds on
the values of the classes that $\theta$ binds.  Substitutions are found by
e-matching \citep{demoura2007efficient}: the library is indexed by the head
symbols of its patterns, and each new claim retrieves the schemas with a
pattern of a matching head.  A proposal $c$ is pruned if a certified schema
matches $\eg(s\cup\{c\})$ with a substitution that uses a class changed by $c$.
In Figure~\ref{fig:overview}b, distributivity and the rule for halves put
$(3+6)/2$ in the class of $\bar q$, so the pattern
$\bar q=(\hv{q_1}+\hv{q_2})/2$ matches.

\subsection{Certified Repair Templates}
\label{sec:repair}

\paragraph{Deriving a template.}
Let a conflict be lifted to the schema $(P,\psi)$, and let $p^\star\in P$ be the
pattern of the claim proposed last, of the form $\ell=e$, where $\ell$ is the
term the claim defines, such as $\bar v$.  \method asks the computer algebra
system to solve the axioms and the remaining patterns $P\setminus\{p^\star\}$ for
$\ell$ in terms of the pattern variables.  If the solution $t$ is unique under a
condition $\psi_r$, such as positivity of the quantities, the checker certifies
\begin{equation}
  T\vdash\forall\bar u\,\Bigl(\psi_r(\bar u)\wedge\textstyle\bigwedge\bigl(P\setminus\{p^\star\}\bigr)(\bar u)\rightarrow\ell=t\Bigr),
  \label{eq:template}
\end{equation}
and the template $(P\setminus\{p^\star\},\psi_r,\ell=t)$ is stored with the
schema.  For the averaging mistake, the template is
$\bar v=2\hv{v_1}\hv{v_2}/(\hv{v_1}+\hv{v_2})$ under equal distances and positive
speeds.  Conflicts whose failure has no corrected value, such as dead ends in an
arithmetic game, get no template and only prune.

\paragraph{Applying a template.}
When the schema fires on a proposal under $\theta$ and $\psi_r\theta$ holds, \method
replaces the proposal by the claim $\ell\theta=t\theta$, with constants folded,
and checks it as usual.  The repair saves the resampling after a prune and
any further failures of the same mistake in other forms.

\begin{algorithm}[t]
\caption{\method on a stream}
\label{alg:cognate}
\small
\begin{algorithmic}[1]
\State $\lib\gets$ schemas translated along certified interpretations
\For{each problem $x$ of family $F$}
  \State $s\gets$ givens of $x$; build $\eg(s)$
  \While{$x$ unsolved and budget remains}
    \State propose claim $c$; insert $c$ into $\eg(s)$ and saturate
    \If{a certified schema of $\lib_F$ e-matches using $c$}
      \If{it has a template with $\psi_r\theta$ true}
        \State $c\gets(\ell=t)\theta$ \Comment{certified repair}
      \Else
        \State prune $c$; \textbf{continue}
      \EndIf
    \EndIf
    \If{the check of $s\cup\{c\}$ fails}
      \State lift the certified conflict to $\sigma$; derive its template
      \State add $\sigma$ to $\lib_F$ and its translations to $\lib_{F'}$
      \State backjump in $s$
    \Else
      \State $s\gets s\cup\{c\}$
    \EndIf
  \EndWhile
\EndFor
\end{algorithmic}
\end{algorithm}

\subsection{Transfer across Task Families}
\label{sec:interp}

\paragraph{Interpretations.}
An \emph{interpretation} $\iota$ from family $A$ to family $B$ maps each symbol of
$\Sigma_A$ to a term or formula over $\Sigma_B$, with a predicate that relativizes
quantifiers to the intended domain, such as positive quantities.  It is
\emph{certified} if $\chk_B$ proves $T_B\vdash\iota(\alpha)$ for every axiom $\alpha$ of
$T_A$; this is a finite set of queries, issued once per interpretation.  The map
from speed to flow problems sends distance to volume, speed to flow rate, and
time to time, and its translated axioms, $V_i=q_it_i$ and the definition of the
average rate, hold in the flow family.  Interpretations can be written by hand or
proposed by a language model from the two signatures; certification makes a
wrong proposal harmless, because it is rejected.

\paragraph{Translating the library.}
\method keeps one library per family and, whenever it learns a certified schema
or template in family $A$, adds its translation along every certified
interpretation from $A$.  Translation renames symbols and relativizes the side
condition, so it costs no checker query.  A family seen for the first time
starts with the translations of what all other families have learned.

\subsection{Certified Fragments of Open-Ended Tasks}
\label{sec:fragment}

Competition mathematics has no checker that certifies a final answer, but many
of its steps assert algebraic facts: identities, equations between expressions,
and evaluations.  \method treats these claims as a fragment with the axioms of
the rational or real field and certifies a claim false when the computer
algebra system refutes it, by symbolic simplification of the difference of the
two sides or by an exact counterexample.  A refuted claim and the claims it was
derived from form a certified conflict of the fragment, which lifts as before;
the expansion $(a+b)^2=a^2+b^2$ lifts to the schema
$\{(\hv a+\hv b)^2=\hv a^2+\hv b^2\}$ under $\hv a\hv b\neq0$, with the template
$\hv a^2+2\hv a\hv b+\hv b^2$.  Claims outside the fragment are never pruned, and
uncertified conflicts only appear in the prompt as patterns to avoid.

\section{Analysis}
\label{sec:analysis}

The guarantees of certified schemas extend to each mechanism of \method.  Proofs
are in Appendix~\ref{app:proofs}.

\paragraph{Matching modulo the theory.}
E-matching recognizes more recurrences without adding unsafe prunes.

\begin{proposition}[Sound matching modulo rules]
\label{prop:ematch}
Let every rule of $R$ be proved by $T$ and let $\sigma$ be certified.  If $\sigma$
matches $\eg(s)$ under $\theta$, then $T\cup s\vdash\bot$, so pruning never
removes a valid solution.  Matches are monotone: every match of $\eg(s)$ remains a
match after further rules, saturation steps, or claims, and if the rules of
the normalizer are in $R$ and saturation reaches the normal forms, every
syntactic match of normalized claims is an e-match.
\end{proposition}

\noindent
The bounds on saturation affect only how many recurrences are recognized, not
whether a prune is safe.  Unsafe prunes can still arise from a wrong axiom, a
wrong rule certificate, or a wrong schema certificate, but not from matching.

\paragraph{Repairs.}
A repair is the value that the axioms force, given the claims it was matched
against.

\begin{proposition}[Certified repairs]
\label{prop:repair}
If Equation~\ref{eq:template} is certified and the schema fires on a proposal
under $\theta$ with $\psi_r\theta$ true, then the repaired claim is entailed by
$T$ and the claims of $s$ that match $P\setminus\{p^\star\}$.  In particular,
every valid solution that contains those claims contains the repaired value.
\end{proposition}

\noindent
A repair can still fail its check when an earlier claim of the state is wrong;
it then yields a conflict that implicates those claims, as any failed check
does.

\paragraph{Transfer.}
Certification survives translation.

\begin{proposition}[Transfer by interpretation]
\label{prop:interp}
If $\iota$ is a certified interpretation from $A$ to $B$ and the schema $(P,\psi)$
is certified in $A$, then $(\iota(P),\iota(\psi))$ is certified in $B$, and so is the
translation of a certified template.  Consequently, pruning and repair with
translated schemas never remove a valid solution of a problem in $B$.
\end{proposition}

\noindent
With $K$ families linked by certified interpretations, a failure mode whose
occurrences in each family are covered by the translation of one schema is
discovered once in total rather than once per family.

\paragraph{Fragments.}
On open-ended tasks, \method prunes only traces that contain a false algebraic
claim.

\begin{proposition}[Fragment soundness]
\label{prop:fragment}
If every certified conflict of the fragment is refuted by a correct computer
algebra procedure, then no trace whose algebraic claims are all true is pruned.
\end{proposition}

\noindent
A trace with a false step and a correct final answer can still be pruned; such
traces are not valid solutions, but they can count as correct under answer-only
grading, and the experiments report this effect.

\section{Experiments}
\label{sec:experiments}

The experiments test whether matching modulo the theory, certified repairs,
transfer across families, and certified fragments each improve on schemas
matched by syntax within one family.

\subsection{Setup}
\label{sec:setup}

\paragraph{Streams.}
Six task families with certified checkers form streams of 500 test problems
each.  \emph{Speed}, \emph{Flow}, \emph{Work}, and \emph{Mixture} are generated
from programmatic templates, with 100 further development problems each;
numbers are sampled from the integers 1 to 100, and instances with nonpositive
quantities, division by zero, or overly complex answers are rejected.
\emph{Algebra} has 500 generated problems of equation transformation whose
failure modes come from a hand-written catalog of algebraic transformations,
including wrong expansions, cancellations, and fraction arithmetic.
\emph{Blocksworld} has 500 PlanBench problems \citep{valmeekam2023planbench} with
plans of depth 3 to 7.  The templates, sampling ranges, and deduplication rules
of the generated families are released with the paper.  The quantitative
families are checked with SymPy and Z3 \citep{meurer2017sympy,demoura2008z3}, and
Blocksworld with a deterministic plan checker.  MATH-500
\citep{lightman2024verify}, all 500 problems, is the open-ended task, scored by
exact answer.

\paragraph{Interpretations and order.}
Three hand-written interpretations link the rate families: Speed to Flow
(distance to volume, speed to flow rate), Speed to Work (distance to work, speed
to work rate), and Flow to Mixture (volume to amount, flow rate to the
concentration-weighted component rate).  Every translated axiom is verified with
Z3 or SymPy.  Speed and Mixture are linked only through Flow, since composing
certified interpretations gives a certified interpretation.  The families are
solved in the fixed order Speed, Flow, Work, Mixture, Algebra, Blocksworld, so
Flow, Work, and Mixture start from translated libraries.

\paragraph{Model and budget.}
Qwen2.5-7B-Instruct \citep{yang2024qwen25} generates all claims, with a budget of
16K generated tokens per problem on every task; symbolic checks consume no
tokens and are counted as checker calls.  Online claim checks are reported
separately from the queries that lift conflicts and certify templates.  Rewrite
rules and interpretations are certified once, before the streams are processed,
and are not charged to any problem.  The six families contain 151 certified
equations, compiled into 226 directed rewrite rules, which takes 151 theorem
queries.  The three interpretations require 29 further checks, 19 translated
axioms and 10 domain-closure obligations, and all one-time certification takes
3.4 seconds on one CPU core (Appendix~\ref{app:rules}).  Saturation runs for 4
rounds with at most 20K e-nodes.  Three seeds shuffle the problems within each
family and control sampling.  All methods share the generator, its candidates,
the checkers, and the budget.

\paragraph{Methods.}
\emph{Verifier-guided search} checks each step where a local check is available
and backtracks on failure, but learns nothing across problems.
\emph{Per-problem nogoods} lift certified conflicts within a problem and clear
the library after it.
\emph{Syntactic schemas} lift conflicts into schemas and match them by
normalized syntax.  \emph{Learned entailment} matches the same lifted schemas
with DeBERTa-v3-large fine-tuned on MNLI \citep{he2023debertav3}, which receives
the claim, the state, and the schema's patterns; its threshold, about 0.94, is
tuned on the development problems for 98\% prune precision.  Neither baseline
uses repair templates or translated libraries, so they compare matchers, and the
ablations separate the contributions of repair and transfer.  \method uses all
three mechanisms.

\paragraph{Safety.}
Pruning safety is measured on frozen candidate lattices generated in advance,
on which every matcher sees the same proposals.  \emph{Post-pruning
reachability} is the share of problems whose lattice still reaches an accepted
terminal within the budget after pruning, and the \emph{last-correct-path
loss} is its drop, in points, relative to the unpruned lattice.  Claims created
by repairs are not part of a frozen lattice and are not counted.

\begin{table*}[t]
\centering
\small
\setlength{\tabcolsep}{4.5pt}
\begin{tabular}{@{}lccccccccc@{}}
\toprule
& \multicolumn{7}{c}{Accuracy (\%)} & \multicolumn{2}{c}{Cost per problem} \\
\cmidrule(lr){2-8}\cmidrule(l){9-10}
Method & Speed & Flow & Work & Mixture & Algebra & Blocksworld & Average & Tokens & Checks \\
\midrule
Verifier-guided search & 79.8 & 77.8 & 76.2 & 74.6 & 76.8 & 82.8 & 78.0 & 13.9K & 29.6 \\
Per-problem nogoods & 81.0 & 79.2 & 77.6 & 75.8 & 78.4 & 84.0 & 79.3 & 12.8K & 26.8 \\
Syntactic schemas & 82.6 & 81.0 & 79.4 & 77.2 & 80.2 & 85.0 & 80.9 & 11.4K & 23.5 \\
Learned entailment & 83.2 & 81.7 & 80.0 & 77.8 & 80.7 & 85.3 & 81.5 & 11.1K & 22.9 \\
\method & \textbf{85.6} & \textbf{84.4} & \textbf{82.8} & \textbf{80.2} & \textbf{83.5} & \textbf{86.4} & \textbf{83.8} & \textbf{8.9K} & \textbf{18.1} \\
\bottomrule
\end{tabular}
\caption{Accuracy on the six certified streams with Qwen2.5-7B-Instruct under a
budget of 16K generated tokens, averaged over three seeds, with generated tokens
and checker calls per problem.  Checker calls count online claim checks.
Schema-lifting and repair-template certification queries are reported
separately (Table~\ref{tab:queries}); including them yields 20.8 total queries
per problem for \method.  Differences in the text use unrounded averages.}
\label{tab:main}
\end{table*}

\subsection{Main Results}
\label{sec:main}

\method is the most accurate method on every stream (Table~\ref{tab:main}).  Its
average accuracy is 83.8\%, 2.4 points above learned entailment, with a
paired-bootstrap 95\% confidence interval of $[+1.6,+3.2]$, and 2.9 points above
syntactic schemas.  It also uses 19.8\% fewer generated tokens and 21.0\% fewer
online checker calls than learned entailment, and 21.9\% and 23.0\% fewer than
syntactic schemas.  Including the queries that lift conflicts and certify
templates, \method issues 20.8 checker queries per problem, against 25.9 for
learned entailment and 26.6 for syntactic schemas (Table~\ref{tab:queries}).  The gain over learned entailment is 2.4 to 2.8 points on the
five quantitative streams and 1.1 on Blocksworld.  The baselines differ from \method in
matching and also lack repairs and translated libraries; matching alone accounts
for 1.3 of the points, the cost of replacing e-matching by syntax in
Table~\ref{tab:ablation}.

\subsection{Recall and Safety of Matching}
\label{sec:recall}

\begin{figure*}[t]
\centering
\includegraphics[width=\textwidth]{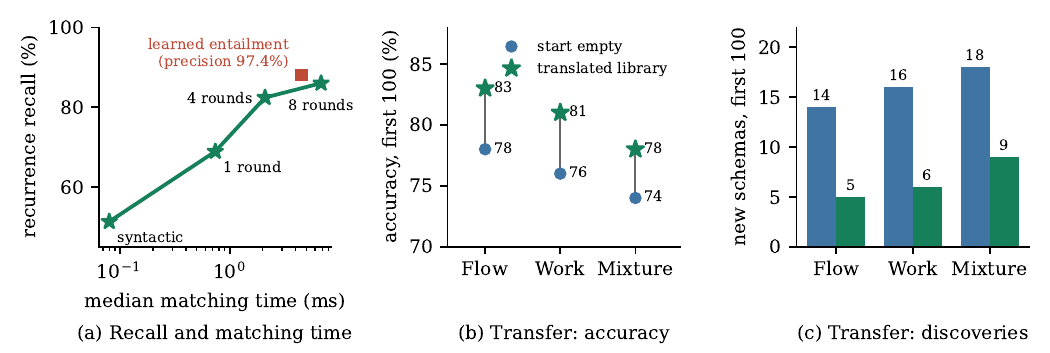}
\caption{(a)~Recall of 2,000 recurrences of known failure modes against median
matching time per claim, for normalized syntactic matching and e-matching with
1, 4, and 8 rounds of saturation; all have prune precision 100\%.
(b,~c)~Accuracy and newly discovered schemas in the first 100 problems of a
target family, starting empty or from the library translated from other
families.  Appendix~\ref{app:numbers} lists the values.}
\label{fig:matching}
\end{figure*}

\begin{table}[t]
\centering
\small
\setlength{\tabcolsep}{4pt}
\begin{tabular}{@{}lcc@{}}
\toprule
Method & Reachability & Loss \\
\midrule
Unpruned lattice & 85.1 & -- \\
\midrule
Per-problem nogoods & 85.1 & 0.0 \\
Syntactic schemas & 85.1 & 0.0 \\
Learned entailment & 83.8 & 1.3 \\
\method e-matching & 85.1 & 0.0 \\
\bottomrule
\end{tabular}
\caption{Post-pruning reachability (\%) on frozen candidate lattices within the
16K budget, and last-correct-path loss in points.}
\label{tab:reach}
\end{table}

E-matching recovers most of the recurrences that syntax misses without an unsafe
prune (Figure~\ref{fig:matching}a).  Normalized syntactic matching recognizes
51.3\% of 2,000 recurrences of known failure modes.  One round of saturation
raises this to 68.9\%, four rounds to 82.4\%, and eight to 86.0\%, all with prune
precision 100\%.  Learned entailment recognizes 88.1\%, but 2.6\% of its prunes
are unsafe, slightly more than the 2\% its threshold was tuned for on the
development problems.  The median matching time grows from 0.08\,ms for syntax to 2.1\,ms at
the default four rounds and 6.8\,ms at eight, against 4.5\,ms for learned
entailment, small next to generating a claim.

On the frozen lattices, every exact matcher keeps the reachability of the
unpruned lattice, 85.1\% (Table~\ref{tab:reach}), as
Proposition~\ref{prop:ematch} states.  Learned entailment lowers it to 83.8\%, so
it removes the last correct path on 1.3 points of problems.

\subsection{Certified Repairs}
\label{sec:repair-results}

\begin{table}[t]
\centering
\small
\begin{tabular}{@{}lr@{}}
\toprule
Measure & Value \\
\midrule
Certified conflicts with a unique template & 68.4\% \\
Schema matches satisfying the repair condition & 61.7\% \\
Repaired claims passing their immediate check & 88.9\% \\
Resamples saved per applied repair & 2.1 \\
Tokens saved against prune-and-resample & 16.8\% \\
\bottomrule
\end{tabular}
\caption{Certified repair templates on the certified streams.}
\label{tab:repair}
\end{table}

Most conflicts determine their own correction (Table~\ref{tab:repair}).  The
computer algebra system finds a unique template for 68.4\% of certified
conflicts, and 61.7\% of schema matches satisfy the template's condition, so the
proposal is repaired rather than pruned.  Of the repaired claims, 88.9\% pass
their immediate check.  The others fail because an earlier claim of the state is
wrong, which Proposition~\ref{prop:repair} allows: a template is correct relative
to the claims it is matched against.  Each applied repair saves 2.1 resamples on
average, and repairs save 16.8\% of generated tokens relative to pruning and
resampling, the difference between \method and its variant without templates in
Table~\ref{tab:ablation}.

\subsection{Transfer across Families}
\label{sec:transfer}

Translated libraries help most at the start of a family, when it has made few
mistakes of its own (Figure~\ref{fig:matching}b,c).  In the first 100 problems,
starting from the translated library raises accuracy from 78.0\% to 83.0\% on
Flow, from 76.0\% to 81.0\% on Work, and from 74.0\% to 78.0\% on Mixture.  The
number of schemas that the family must discover itself falls from 14 to 5, 16 to
6, and 18 to 9, by 50 to 64\%, so most failure modes of a new family have already
been made, and certified, elsewhere.

The order of the families matters less than this suggests.  Averaged over all
24 orders of the four rate families, macro accuracy on them is 82.4\%, 0.9
points below the fixed order, with 6.9\% more tokens, 7.9\% more checker calls,
and 14.6 instead of 10.8 schemas discovered per family
(Table~\ref{tab:transfer}).  A random order delays transfer to the families that
come early, but their libraries converge as the stream proceeds.

\subsection{Open-Ended Mathematics}
\label{sec:math}

On MATH-500, schemas certified on the algebraic fragment raise exact-answer
accuracy from 72.0\% to 74.4\% with 14.2\% fewer generated tokens, and 1.2 points
above syntactically matched fragment schemas (Table~\ref{tab:math}).  Online checker
calls fall from 27.8 to 21.7 per problem.  \method also issues 1.8 lifting and
0.8 template queries per problem, and the per-problem and syntactic schemas issue
2.1 and 3.0 lifting queries; counted together, \method's 24.3 queries remain
below the 27.8 to 28.5 of every baseline.  On 0.6\%
of problems, \method prunes a trace that reaches the correct answer through a
false algebraic step.  Measured on traces whose algebraic claims are all true,
the reachability loss is zero, as Proposition~\ref{prop:fragment} states; under
answer-only grading it is 0.6 points.

\subsection{Ablations}
\label{sec:ablation}

Table~\ref{tab:ablation} removes one component at a time.  Replacing e-matching
by syntactic matching costs the most accuracy, 1.3 points, and 1.3K tokens.
Removing repair templates costs 0.9 points and the most tokens, 1.8K, and
removing translated libraries 0.9 points and 0.8K tokens.  Disabling the schemas
that need a side condition costs 1.0 point.  Side conditions cannot simply be
dropped, because the certificate of such a schema holds only under its
condition; disabling those schemas is the sound alternative.  Rebuilding the
e-graph from the state for every proposal instead of updating it incrementally
gives the same accuracy, tokens, and checker calls, but raises the median time
per proposal for insertion, saturation, and e-matching from 2.1 to 7.8\,ms, and
the 95th percentile from 6.7 to 24.6\,ms, 3.7 times slower.

\section{Related Work}
\label{sec:related}

\paragraph{Search and verification for reasoning.}
Self-consistency votes over sampled traces \citep{wang2023self}, and Tree of
Thoughts, Graph of Thoughts, RAP, and LATS search over partial states
\citep{yao2023tree,besta2024graph,hao2023rap,zhou2024lats}.  Process reward
models and ProcessBench score and localize errors in steps
\citep{uesato2022solving,lightman2024verify,zheng2025processbench}, and
Self-Refine, Reflexion, and CRITIC revise from feedback
\citep{madaan2023selfrefine,shinn2023reflexion,gou2024critic}.  SWAP verifies
steps against an entailment-graph world model \citep{xiong2025deliberate}, MLR
separates plan descriptors from step execution \citep{xiong2026enhancing},
DeepControl adapts how much retrieved information enters search-augmented
reasoning \citep{xiong2026adaptive}, and LLM-Modulo frameworks pair generation
with sound external checkers \citep{kambhampati2024llmmodulo}.  \method turns
certified failures into constraints and repairs that carry over to later
problems and other task families.

\paragraph{Experience across problems.}
Buffer of Thoughts reuses thought templates across problems
\citep{yang2024buffer}, ExpeL distills experiences into natural-language insights
\citep{zhao2024expel}, and Dynamic Cheatsheet keeps a memory of strategies that
it updates at test time \citep{suzgun2025cheatsheet}.  These memories advise
the model in natural language and are applied by its own judgment; \method's
schemas are applied by e-matching, prune or repair only with a certificate, and
travel between families only along certified interpretations.

\paragraph{Learning from failures in symbolic search.}
Dependency-directed backtracking and truth maintenance record why
contradictions arise \citep{stallman1977forward,doyle1979tms}, nogood and clause
learning store conflicts so that search does not repeat them
\citep{dechter1990enhancement,silva1999grasp,moskewicz2001chaff}, and
explanation-based generalization lifts an example to the most general form its
explanation supports \citep{mitchell1986ebg,dejong1986ebl}; least general
generalization computes common patterns of terms \citep{plotkin1970note}.
\method keeps lifting and adds matching modulo rules, repairs, and transfer.

\paragraph{E-graphs and theory interpretations.}
Congruence closure decides ground equalities \citep{nelson1980fast}, e-matching
instantiates quantifiers in SMT solvers \citep{demoura2007efficient}, and
equality saturation explores all rewrites of a term at once
\citep{tate2009equality,willsey2021egg}; LGuess uses a language model to propose
checkpoints between which an e-graph finds sound rewrite chains
\citep{peng2025equality}.  \method uses e-graphs in the other direction, to
recognize a known mistake in a new form.  Theory interpretations transport
theorems between theories \citep{enderton2001mathematical} and organize
mathematics as networks of small theories \citep{farmer1992little}, and
structure mapping explains human analogy as alignment of relational structure
\citep{gentner1983structure}.  \method uses certified interpretations as the
analogies along which mistakes transfer.

\begin{table}[t]
\centering
\small
\setlength{\tabcolsep}{3pt}
\begin{tabular}{@{}lcccc@{}}
\toprule
Method & Exact & Tokens & Online & Total \\
\midrule
Verifier-guided search & 72.0 & 12.7K & 27.8 & 27.8 \\
Per-problem schemas & 72.6 & 12.2K & 26.4 & 28.5 \\
Syntactic schemas & 73.2 & 11.8K & 24.9 & 27.9 \\
\method & \textbf{74.4} & \textbf{10.9K} & \textbf{21.7} & \textbf{24.3} \\
\bottomrule
\end{tabular}
\caption{MATH-500 with schemas certified on the algebraic fragment, under a
budget of 16K generated tokens: exact-answer accuracy (\%), generated tokens, and
checker queries per problem, online claim checks alone and in total with the
queries for lifting and template certification.}
\label{tab:math}
\end{table}

\begin{table}[t]
\centering
\small
\setlength{\tabcolsep}{4pt}
\begin{tabular}{@{}lccc@{}}
\toprule
Configuration & Accuracy & Tokens & Checks \\
\midrule
\method & \textbf{83.8} & \textbf{8.9K} & \textbf{18.1} \\
Syntactic matching only & 82.5 & 10.2K & 21.1 \\
No repair templates & 82.9 & 10.7K & 22.0 \\
No cross-family transfer & 82.9 & 9.7K & 20.1 \\
No conditional schemas & 82.8 & 9.8K & 20.3 \\
Non-incremental e-graph & 83.8 & 8.9K & 18.1 \\
\bottomrule
\end{tabular}
\caption{Ablations on the certified streams: average accuracy and generated
tokens and checker calls per problem.}
\label{tab:ablation}
\end{table}

\section{Conclusion}
\label{sec:conclusion}

A reasoning mistake that a checker can explain recurs in new forms, demands a
correction, and appears across task families.  \method recognizes it modulo the
rewrites a family's axioms prove, replaces it by the value the axioms entail,
carries it to other families along certified interpretations, and certifies the
algebraic fragment of open-ended tasks.  Each mechanism keeps the soundness of
certified schemas, so a larger library never prunes a valid solution.  On six
certified streams, \method improves average accuracy by 2.4 points over learned
entailment matching with a fifth fewer tokens and checker calls, and it keeps
every reachable solution that learned entailment loses on 1.3 points of
problems.

\section*{Limitations}

\method needs symbolic checkers, rewrite rules, and, for transfer,
interpretations between families, which are available for quantitative,
algebraic, and planning tasks but not for most open-ended text.  Saturation is
bounded: four rounds recognize 82.4\% of recurring mistakes against 88.1\% for a
learned matcher, and more rounds cost matching time.  Repair templates exist for
68.4\% of certified conflicts, and 11.1\% of repaired claims still fail because
an earlier claim is wrong.  Gains are smaller on Blocksworld, 1.1 points, where
many failures are plan-specific.  On MATH-500, fragment pruning removes traces
with false algebraic steps even when their final answers are correct, on 0.6\%
of problems.

\bibliography{refs}

\newpage
\appendix

\section{Proofs}
\label{app:proofs}

\paragraph{Proposition~\ref{prop:ematch}.}
Every equivalence in $\eg(s)$ is a consequence of $T\cup s$.  This holds for the
merges from claims, which assert the equalities, and for merges with $\top$,
which assert atoms of $s$.  Congruence closure merges $f(\bar a)$ and $f(\bar b)$
only when $\bar a$ and $\bar b$ are pairwise equivalent, which is sound by the
equality axioms, and applying a rule $\ell\approx r$ merges $\ell\theta'$ with $r\theta'$
for some substitution $\theta'$, which is sound because $T\vdash\forall\bar x\,(\ell=r)$.
By induction on the merges, every pair of terms in one class is provably equal
from $T\cup s$, and the e-class analysis assigns a class only a value that one of
its terms provably has.  If $\sigma$ matches under $\theta$, each pattern of
$P\theta$ is therefore provable from $T\cup s$, and $\psi\theta$ holds, so
Equation~\ref{eq:certified} instantiated at $\theta$ gives $T\cup s\vdash\bot$.
A valid solution is consistent with $T$, so it cannot contain $s$.  For
monotonicity, e-graph operations only add terms and merge classes; a term
represented in a class stays represented in the merged class, so every
substitution that matched still matches.  If the normalizer's rules are in $R$,
and saturation reaches the normal forms, the normal form of each claim is in
the class of the claim, so a syntactic match of normal forms is an e-match.\hfill$\square$

\paragraph{Proposition~\ref{prop:repair}.}
The claims of $s$ that match $P\setminus\{p^\star\}$ under $\theta$ are, by
Proposition~\ref{prop:ematch}, entailed equalities and atoms whose instances
$\bigl(P\setminus\{p^\star\}\bigr)\theta$ are provable from $T\cup s$.  Instantiating
Equation~\ref{eq:template} at $\theta$, with $\psi_r\theta$ true, gives
$T\cup s\vdash\ell\theta=t\theta$.  A valid solution that contains those claims
satisfies $T$ and the instantiated patterns, so its value of $\ell\theta$ equals
$t\theta$.\hfill$\square$

\paragraph{Proposition~\ref{prop:interp}.}
This is the interpretation theorem \citep[Section~2.7]{enderton2001mathematical}.
A derivation of Equation~\ref{eq:certified} from $T_A$ uses finitely many axioms
of $T_A$; translating every formula of the derivation by $\iota$, which commutes
with the connectives and relativizes quantifiers, gives a derivation of the
translated statement from the translated axioms, each of which $T_B$ proves.  The
relativization predicate is nonempty in $B$ and closed under the translations of
the function symbols, which the certification queries include.  The same
argument applies to Equation~\ref{eq:template}.  Soundness of pruning and repair
in $B$ then follows from Propositions~\ref{prop:ematch}
and~\ref{prop:repair}.\hfill$\square$

\paragraph{Proposition~\ref{prop:fragment}.}
A certified conflict of the fragment is a set of algebraic claims together with
a refutation from the field axioms.  If the computer algebra procedure is
correct, the claims cannot all be true, and so neither can those of any state a
lifted schema matches, by Proposition~\ref{prop:ematch} applied to the fragment's
axioms and rules.  A trace whose algebraic claims are all true therefore never
reaches a state that a fragment schema matches, and it is never
pruned.\hfill$\square$

\section{Worked Example}
\label{app:example}

This appendix recomputes Figure~\ref{fig:overview}.

\paragraph{The source conflict.}
In speed problem 12, a trip has two halves of 60\,km driven at 60 and 40\,km/h.
The model claims $d_1=d_2=60$ and $\bar v=(60+40)/2=50$, and the check of the total
time fails: $60/60+60/40=2.5$\,h, not $120/50=2.4$\,h.  Lifting gives the schema
$\{\hv{d_1}=\hv{d_2},\ \bar v=(\hv{v_1}+\hv{v_2})/2\}$ under $\hv{v_1}\neq\hv{v_2}$:
with equal distances $\hv d$, the total time is $\hv d/\hv{v_1}+\hv d/\hv{v_2}$, and
it equals $2\hv d/\bar v$ with the arithmetic mean only when
$(\hv{v_1}-\hv{v_2})^2=0$.

\paragraph{The template.}
Solving $2\hv d/\bar v=\hv d/\hv{v_1}+\hv d/\hv{v_2}$ for $\bar v$, with positive
quantities, gives $\bar v=2\hv{v_1}\hv{v_2}/(\hv{v_1}+\hv{v_2})$, which the checker
certifies under $\hv{d_1}=\hv{d_2}$; for problem 12 it is
$2\cdot60\cdot40/100=48$\,km/h.

\paragraph{The interpretation.}
The map $\iota$ sends $d_i\mapsto V_i$, $v_i\mapsto q_i$, $t_i\mapsto t_i$, and
$\bar v\mapsto\bar q$.  The speed axioms $d_i=v_it_i$ and
$\bar v=(d_1+d_2)/(t_1+t_2)$ translate to $V_i=q_it_i$ and
$\bar q=(V_1+V_2)/(t_1+t_2)$, which are axioms of the flow family, so $\iota$ is
certified with two queries.  The schema and the template translate to
$\{\hv{V_1}=\hv{V_2},\ \bar q=(\hv{q_1}+\hv{q_2})/2\}$ under $\hv{q_1}\neq\hv{q_2}$
and $\bar q=2\hv{q_1}\hv{q_2}/(\hv{q_1}+\hv{q_2})$.

\paragraph{The match.}
A flow problem fills 12\,L at 3\,L/min and then 12\,L at 6\,L/min, so the givens
put $V_1$, $V_2$, and $12$ in one e-class.  The proposal
$\bar q=3\cdot\frac12+6\cdot\frac12$ normalizes to a sum of two products and is
not an instance of $(\hv{q_1}+\hv{q_2})/2$.  In the e-graph, distributivity adds
$(3+6)\cdot\frac12$ to the class of $\bar q$, and the rule $x\cdot\frac12\approx x/2$ adds
$(3+6)/2$; constant folding gives the class the value 4.5.  The pattern matches
with $\hv{q_1}=3$ and $\hv{q_2}=6$, and the side condition $3\neq6$ holds.

\paragraph{The repair.}
The template gives $\bar q=2\cdot3\cdot6/(3+6)=4$\,L/min.  The two halves take
$12/3=4$ and $12/6=2$ minutes, so 24\,L in 6 minutes is indeed 4\,L/min, and the
repaired claim passes the check.

\begin{table}[t]
\centering
\small
\setlength{\tabcolsep}{2.5pt}
\begin{tabular}{@{}lcccc@{}}
\toprule
Method & Online & Lifting & Template & Total \\
\midrule
\multicolumn{5}{@{}l}{\emph{Certified streams}} \\
Verifier-guided search & 29.6 & 0.0 & 0.0 & 29.6 \\
Per-problem nogoods & 26.8 & \multicolumn{2}{c}{2.4} & 29.2 \\
Syntactic schemas & 23.5 & \multicolumn{2}{c}{3.1} & 26.6 \\
Learned entailment & 22.9 & \multicolumn{2}{c}{3.0} & 25.9 \\
\method & \textbf{18.1} & 1.9 & 0.8 & \textbf{20.8} \\
\midrule
\multicolumn{5}{@{}l}{\emph{MATH-500}} \\
Verifier-guided search & 27.8 & 0.0 & 0.0 & 27.8 \\
Per-problem schemas & 26.4 & 2.1 & 0.0 & 28.5 \\
Syntactic schemas & 24.9 & 3.0 & 0.0 & 27.9 \\
\method & \textbf{21.7} & 1.8 & 0.8 & \textbf{24.3} \\
\bottomrule
\end{tabular}
\caption{Checker queries per problem: online claim checks, queries that certify
lifted schemas, and queries that certify repair templates.  On the certified
streams, the baselines' lifting and certification queries are reported
together.}
\label{tab:queries}
\end{table}

\begin{table}[t]
\centering
\small
\setlength{\tabcolsep}{1.6pt}
\begin{tabular}{@{}lcccc@{}}
\toprule
Matcher & Recall & Precision & Time & \\
\midrule
Normalized syntactic & 51.3 & 100.0 & 0.08 & \\
E-matching, 1 round & 68.9 & 100.0 & 0.74 & \\
E-matching, 4 rounds & 82.4 & 100.0 & 2.1 & \\
E-matching, 8 rounds & 86.0 & 100.0 & 6.8 & \\
Learned entailment & 88.1 & 97.4 & 4.5 & \\
\midrule
& \multicolumn{2}{c}{Accuracy} & \multicolumn{2}{c}{New schemas} \\
\cmidrule(lr){2-3}\cmidrule(l){4-5}
Target & Empty & Translated & Empty & Translated \\
\midrule
Flow & 78.0 & 83.0 & 14 & 5 \\
Work & 76.0 & 81.0 & 16 & 6 \\
Mixture & 74.0 & 78.0 & 18 & 9 \\
\midrule
Order & Acc. & Tokens & Checks & Schemas \\
\midrule
Fixed order & 83.3 & 8.7K & 17.8 & 10.8 \\
Random (24 orders) & 82.4 & 9.3K & 19.2 & 14.6 \\
\bottomrule
\end{tabular}
\caption{Numbers behind Figure~\ref{fig:matching} and the order of the
families.  Top: recurrence recall and prune precision (\%) and median matching
time per claim (ms) on 2,000 recurrences.  Middle: first 100 problems of each
target family, starting with an empty library or with the translated library.
Bottom: macro accuracy (\%) over Speed, Flow, Work, and Mixture, tokens and
checker calls per problem, and schemas discovered per family, for the fixed
order and averaged over all 24 orders.}
\label{tab:transfer}
\end{table}

\section{Rewrite Rules and Matching}
\label{app:rules}

\paragraph{Rules.}
Each family's rule set contains the field identities for $+$ and $\cdot$
(commutativity, associativity, distributivity, identities, and inverses on
nonzero terms), conversions between the family's units, and one unfolding per
defined symbol.  Rules that introduce a division are guarded by a nonzero
condition, which the e-class analysis checks on constants.  Each equation is
certified once by the family's checker, and an equation used in both directions
or under conditions compiles into several directed rules without further
queries (Table~\ref{tab:onetime}).  On one AMD EPYC 7R13 core with SymPy and Z3,
the 151 equation queries take 2.6\,s in total, with a median of 8.4\,ms and a
95th percentile of 31\,ms, and the 29 interpretation checks take 0.83\,s, with a
median of 15.7\,ms and a 95th percentile of 72\,ms.

\begin{table}[t]
\centering
\small
\setlength{\tabcolsep}{4pt}
\begin{tabular}{@{}lcc@{}}
\toprule
Family & Equations & Directed rules \\
\midrule
Speed & 24 & 36 \\
Flow & 25 & 38 \\
Work & 24 & 36 \\
Mixture & 29 & 44 \\
Algebra & 31 & 48 \\
Blocksworld & 18 & 24 \\
\midrule
Total & 151 & 226 \\
\midrule
Interpretation & Axioms & Domain/closure \\
\midrule
Speed $\to$ Flow & 6 & 3 \\
Speed $\to$ Work & 6 & 3 \\
Flow $\to$ Mixture & 7 & 4 \\
\midrule
Total & 19 & 10 \\
\bottomrule
\end{tabular}
\caption{One-time certification: certified equations and the directed rewrite
rules compiled from them per family, and the axiom and domain-closure checks
that certify each interpretation.}
\label{tab:onetime}
\end{table}

\paragraph{Saturation.}
Rules are applied in rounds until no class changes or the bounds on rounds and
nodes are reached.  The e-graph of a state is kept across proposals, and a new
claim adds its terms, merges, and one round of rebuilding before matching, so
the cost of saturation is paid incrementally along a trace.

\paragraph{Matching.}
Patterns are compiled to e-matching programs \citep{demoura2007efficient}, and the
library index maps each head symbol to the schemas with a pattern of that head.
A match must use a class that the new claim created or changed, which avoids
re-reporting matches of the state before the proposal.

\section{Interpretations}
\label{app:interp}

An interpretation is given by a table that maps each sort, function symbol, and
relation symbol of the source family to a term or formula of the target family,
together with the relativizing predicate.  Certification issues one checker
query per source axiom and one per function symbol for closure of the predicate.
When a language model proposes the table, it receives the two signatures and
their axioms; a proposal with any uncertified query is discarded, so the library
is affected only by interpretations whose translated axioms are theorems of the
target family.

\section{Additional Results}
\label{app:numbers}

Table~\ref{tab:transfer} lists the values behind
Figure~\ref{fig:matching}, together with the comparison of the fixed order of
the rate families with random orders.  Table~\ref{tab:queries} splits the checker queries of
Tables~\ref{tab:main} and~\ref{tab:math} into online checks and certification
queries.  Recall is
measured on 2,000 recurrences of failure modes that the library already covers,
and transfer on the first 100 problems of each target family.

\end{document}

%% file: figures/overview.tex
\definecolor{cSlate}{HTML}{3D5A80}
\definecolor{cRust}{HTML}{C8553D}
\definecolor{cOlive}{HTML}{6A8D3A}
\definecolor{cGray}{HTML}{B5B9BF}
\begin{tikzpicture}[font=\sffamily\small,
  lab/.style={font=\sffamily\scriptsize, text=cSlate!90!black},
  ttl/.style={font=\sffamily\bfseries\small, anchor=west, text=cSlate!90!black},
  thy/.style={rectangle, rounded corners=3pt, draw=cSlate, line width=0.7pt, fill=cSlate!6, align=left, inner sep=3pt, font=\sffamily\scriptsize, minimum width=24mm},
  sch/.style={rectangle, draw=cRust, line width=0.7pt, fill=cRust!7, align=left, inner sep=3pt, font=\sffamily\scriptsize, minimum width=27mm, minimum height=15mm},
  en/.style={rectangle, rounded corners=1pt, draw=cSlate!70, fill=white, inner sep=2pt, font=\sffamily\scriptsize, minimum height=4.8mm},
  ec/.style={rectangle, rounded corners=4pt, draw=cSlate!60, dashed, line width=0.6pt, inner sep=3pt},
  rw/.style={-{Stealth[length=1.6mm]}, cOlive, line width=0.7pt},
  card/.style={rectangle, rounded corners=2pt, draw=cOlive, line width=0.8pt, fill=cOlive!8, align=left, inner sep=4pt, font=\sffamily\scriptsize}]
\node[ttl] at (-0.3,4.35) {(a) Translate a schema across families};
\node[thy, minimum width=19mm] (spd) at (0.9,3.30) {\textbf{Speed}\\$d_i=v_it_i$\\$\bar v=\sum d/\sum t$};
\node[thy, minimum width=19mm] (flw) at (5.3,3.30) {\textbf{Flow}\\$V_i=q_it_i$\\$\bar q=\sum V/\sum t$};
\draw[-{Stealth[length=2mm]}, cSlate, line width=0.9pt] (spd.east) -- node[above, lab]{$\iota$: $d\mapsto V$, $v\mapsto q$} (flw.west);
\node[lab, text=cOlive!80!black, anchor=north, align=center] at (3.1,3.18) {axioms map\\to theorems \checkmark};
\node[sch] (s1) at (0.95,1.20) {learned in problem 12\\$?d_1{=}?d_2$\\$\bar v=(?v_1{+}?v_2)/2$\\if $?v_1\neq ?v_2$};
\node[sch, fill=cRust!14] (s2) at (5.25,1.20) {translated before any\\flow problem is solved\\$?V_1{=}?V_2$\\$\bar q=(?q_1{+}?q_2)/2$\\if $?q_1\neq ?q_2$};
\draw[-{Stealth[length=2mm]}, cRust, line width=0.9pt] (s1.east) -- node[above, lab, text=cRust]{$\iota$} (s2.west);
\draw[cSlate!50, line width=0.5pt] (spd.south) -- (s1.north);
\draw[cSlate!50, line width=0.5pt] (flw.south) -- (s2.north);
\node[lab, anchor=north west, text=cOlive!80!black] at (-0.3,0.20) {repair template: $\bar v=2?v_1?v_2/(?v_1{+}?v_2)$, also translated};
\begin{scope}[xshift=7.55cm]
\node[ttl] at (-0.2,4.35) {(b) Match modulo the theory};
\node[lab, anchor=west, align=left] at (-0.2,3.75) {new flow problem: 12\,L at 3\,L/min,\\then 12\,L at 6\,L/min};
\node[lab, anchor=west, align=left] at (-0.2,3.22) {proposal: $\bar q=3\cdot\frac12+6\cdot\frac12$};
\node[en] (n1) at (0.45,2.55) {$\bar q$};
\node[en] (n2) at (1.85,2.55) {$3\cdot\frac12+6\cdot\frac12$};
\node[en] (n3) at (1.85,1.65) {$(3+6)\cdot\frac12$};
\node[en, draw=cRust, line width=1.3pt, fill=cRust!10] (n4) at (1.85,0.75) {$(3+6)/2$};
\node[en] (n5) at (0.45,0.75) {$4.5$};
\node[ec, fit=(n1)(n2)(n3)(n4)(n5)] (cls) {};
\node[lab, anchor=north west] at ([yshift=-0.5mm]cls.south west) {one e-class: provably equal terms};
\draw[rw] (n2) -- node[left, lab, text=cOlive!80!black]{distribute} (n3);
\draw[rw] (n3) -- node[left, lab, text=cOlive!80!black]{$x\cdot\frac12{=}x/2$} (n4);
\node[en] (v1) at (3.95,2.55) {$V_1$};
\node[en] (v2) at (3.95,1.85) {$V_2$};
\node[en] (v3) at (3.95,1.15) {$12$};
\node[ec, fit=(v1)(v2)(v3)] (vcls) {};
\node[lab, anchor=north, align=center] at ([yshift=-0.5mm]vcls.south) {$?V_1{=}?V_2$};
\node[lab, anchor=north west, text=cRust, align=left] at (-0.2,-0.05) {$(?q_1{+}?q_2)/2$ matches with $?q_1{=}3$, $?q_2{=}6$;\\a normalizing matcher sees a different\\normal form and misses it};
\end{scope}
\begin{scope}[xshift=13.75cm]
\node[ttl] at (-0.2,4.35) {(c) Repair, don't just prune};
\node[card, minimum width=44mm, anchor=north west] (rep) at (-0.2,3.95) {side condition $3\neq6$ \checkmark\\[2pt]
\textbf{repair:} $\bar q=\dfrac{2\cdot3\cdot6}{3+6}=4$\,L/min\\[2pt]
certificate: $\frac{12}{3}+\frac{12}{6}=6$\,min, $\frac{24}{6}=4$};
\node[lab, anchor=west] at (-0.2,1.75) {the proposal $\bar q=4.5$ under};
\foreach \y/\n/\v/\c in {1.30/{per-family nogoods}/{fails, resample}/cGray!60!black,
                         0.85/{syntactic schemas}/{fails, resample}/cGray!60!black,
                         0.40/{\textbf{\textsc{Cognate}}}/{\textbf{replaced by repair}}/cOlive!80!black}{
  \node[lab, anchor=west] at (-0.2,\y) {\n};
  \node[lab, anchor=west, text=\c] at (2.25,\y) {\v};
}
\end{scope}
\end{tikzpicture}